%% file: main.tex
\newif\ifisfinal
\newif\ifisarxiv

\isfinalfalse
\isarxivtrue

\ifisfinal
\isarxivtrue
\fi

\ifisarxiv
\documentclass[letterpaper, 10 pt, journal, twoside]{ieeetran}
\else
\documentclass[letterpaper, 10 pt, conference]{ieeeconf}
\fi

\usepackage{amsmath,amsfonts}
\usepackage{algorithmic}
\usepackage{algorithm}
\usepackage{array}
\usepackage[caption=false,font=normalsize,labelfont=sf,textfont=sf]{subfig}
\usepackage{textcomp}
\usepackage{stfloats}
\usepackage{url}
\usepackage{verbatim}
\usepackage{graphicx}
\usepackage{cite}
\usepackage{float}
\usepackage{subcaption}
\usepackage{bm}
\usepackage{amssymb}
\usepackage{graphicx}
\usepackage{color}
\usepackage{xcolor}
\usepackage{nicematrix}
\usepackage{tabularx}
\usepackage{siunitx}
\usepackage{soul}
\ifisfinal
\fi

\ifisarxiv
\else
\fi

\newcommand{\eacom}[1]{{\color{red}[EA: #1]}}

\title{PalmEV: Edge AI for Confined-Space Navigation on a Palm-Sized Drone Using Monocular Embedded Event-Based Vision 
}

\ifisarxiv
\author{Zhitao~Yu$^{*, 1,4}$, Ebrahim~Aleem$^{*,2}$, Aiqi~Hu$^{2}$, Varun~Iyer$^{3}$, Shouei~Tong$^{2}$, Xin~Zhou$^{5}$, \\Sriram~Kodey$^{6}$, Sawyer~Fuller$^{1,2}$%
\ifisfinal
\thanks{Manuscript received: \hl{Month, Day, Year}; Revised \hl{Month, Day, Year}; Accepted \hl{Month, Day, Year}.}%
\thanks{This paper was recommended for publication by Editor \hl{Editor A. Name} upon evaluation of the Associate Editor and Reviewers’ comments.
This research was partially supported by the National Science Foundation through awards ECCS-2054850 and CNS-2235207}%
\else
\thanks{This research was partially supported by the National Science Foundation through awards ECCS-2054850 and CNS-2235207}%
\fi
\thanks{$^*$Authors contributed equally. }%
\thanks{$^{1}$ Zhitao Yu and Sawyer Fuller are with Department of Mechanical Engineering, University of Washington, Seattle, WA, USA
    {\tt\footnotesize zhitaoyu@uw.edu},
    {\tt\footnotesize minster@uw.edu}}%
\thanks{$^{2}$ Ebrahim Aleem, Aiqi Hu, Shouei Tong, and Sawyer Fuller are with Paul G. Allen School of Computer Science and Engineering, University of Washington, Seattle, WA, USA
    {\tt\footnotesize ealeem@uw.edu},
    {\tt\footnotesize aiqihu@uw.edu},
    {\tt\footnotesize shouei@uw.edu}}%
\thanks{$^{3}$ Varun Iyer is with Department of Aeronautics and Astronautics, University of Washington, Seattle, WA, USA
    {\tt\footnotesize varuni@uw.edu}}%
\thanks{$^{4}$ Zhitao Yu is with Department of Applied Mathematics, University of Washington, Seattle, WA, USA}%
\thanks{$^{5}$ Xin Zhou is with the College of Control Science and Engineering, Zhejiang University, Hangzhou, China
    {\tt\footnotesize iszhouxin@zju.edu.cn}}%
\thanks{$^{6}$ Sriram Kodey is with the Department of Mechanical Engineering, Johns Hopkins University, Baltimore, MD, USA
    {\tt\footnotesize skodey1@jh.edu}}%
\thanks{This work was completed at University of Washington.}
\ifisfinal
\thanks{Digital Object Identifier (DOI): see top of this page.} % entered by IEEE staff
\fi
}
\else
\author{}
\fi

\begin{document}

\maketitle

%%%%%%%%%%%%%%%%%%%%%%%%%%%%%%%%%%%%%%%%%%%%%%%%%%%%%%%%%%%%%%%%%%%%%%%%%%%%%%%%
\begin{abstract}
Autonomous navigation for insect-scale aerial robots requires visual perception and control under extreme size, speed, weight, and power (SSWaP) constraints. Motivated by these requirements, we present an event-based visual navigation system operating fully autonomously on a palm-sized quadrotor drone. The system combines a monocular event camera (Prophesee GENX320) with a microcontroller board equipped with a neural processing unit (OpenMV Cam N6). We trained an encoder-decoder network to estimate depth from ternary event masks; a simple steering controller aims in the direction of greater depth, relying on the quadrotor's onboard flight controller to maintain stable forward flight. Hardware-oriented architecture modifications and optimized event preprocessing enable operation at approximately 10~Hz fully onboard. In corridor navigation tasks with checkerboard-patterned walls, we obtained 100\% success in turns of both directions ranging from 45$^\circ$ to 135$^\circ$, with initial heading offsets of up to 60$^\circ$. Architectural comparisons characterize the trade-off between depth accuracy and inference latency. 
%The microcontroller board consumed an average of 587 mW while executing the complete perception and steering pipeline. 
The complete palm-sized event vision (PalmEV) system weighs 56.9 g, more than an order of magnitude less than any previous drone equipped with an event camera. The resource-constrained visual navigation demonstrated here is a step toward even more limited implementations at insect scale. %hese results demonstrate onboard event-based corridor navigation on a resource-constrained aerial platform and quantify resource requirements relevant to future much-smaller insect-scale implementations.

\end{abstract}

\ifisfinal
\fi

%%%%%%%%%%%%%%%%%%%%%%%%%%%%%%%%%%%%%%%%%%%%%%%%%%%%%%%%%%%%%%%%%%%%%%%%%%%%%%%%
\input{1_introduction}
\input{2_methodology}

\input{3_simulation}
\input{4_model_training}

\input{5_hardware_platform}
\input{6_experiments}

\input{7_ablation_study}
\input{8_conclusion}

\ifisarxiv
\section{Acknowledgments}
\noindent

We thank Davide Scaramuzza for guidance on event-based vision, Kwabena Agyeman for guidance on OpenMV board development, and Arjun Subramanian for designing the initial version of the 3D-printed protective enclosure.

\fi

\addtolength{\textheight}{-0cm}  

\bibliographystyle{IEEEtran} 

\bibliography{references}

\end{document}

%% file: 1_introduction.tex
\section{INTRODUCTION}

\ifisarxiv \IEEEPARstart{A}{s} \else As \fi fabrication technology facilitates advances in miniaturizing drones, the question of the right avionics architecture becomes more pressing. As scale reduces to that of an insect, traditional approaches such as emissive rangefinders become too resource-intensive. The passive nature of vision represents an important, biologically-inspired alternative to sensing the outside world (exteroception).

%Classical approaches used in larger drones, which include a gyroscope and one or more laser-based rangefinders, represent a negligible component of the both weight and power. But as scale diminishes to an insect, their inherent power consumption begins to compare to or even eclipse the power required to remain in the air and the mass of the aircraft. At the scale of the UW Robofly, which weighs 150 mg and consumes approximately 500 mW to fly~\cite{chukewad2021robofly}, a 24 mg gyroscope that consumes 1--3 mW (eg. tdk 20600 series) and a laser rangefinder weighing 15 mg and consuming 5 mW, represent significant mass payloads and perhaps a tolerable power payload. However, as scale reduces even further to 10 mg or even 1 mg~\cite{Brooks1989a}, these sensors will clearly exceed the payload. In my recent work, we explored the elimination of the gyroscope in favor of a much lighter and more power efficient accelerometer~\cite{fuller2022gyroscope} and other altitude sensor technology such as a pressure sensor. In a future fully-self contained insect robot, it would be desirable to simplify the sensor payload as much as possible, whcih suggests a heavy reliance on vision. 
A challenge with vision is its inherent high data bandwidth and attendant heavy computation costs. Frame-based cameras struggle here due to motion blur and limited dynamic range, especially under fast ego-motion and challenging lighting, which can destabilize both classical mapping–planning–control pipelines and end-to-end policies that consume images directly. 

Event cameras and event vision (EV) offer an attractive alternative by reporting brightness changes asynchronously, with high temporal resolution and high dynamic range~\cite{gallego2020event}. However, these sensing advantages do not eliminate the computational challenges of onboard visual navigation. Extracting useful scene information from event streams still requires an efficient representation and a processing pipeline compatible with the memory, computation, and power constraints of embedded hardware.

In this paper, we address these challenges through confined-space navigation, in which a robot must identify nearby surfaces and generate steering commands while maintaining stable flight~\cite{conroy2009, 9196877, bhattacharya2024monocular}. Rather than reconstructing a globally consistent map, our simplified approach estimates local scene depth and uses it to select a steering direction. %This formulation allows learned visual perception to be combined with a lightweight steering controller.

\begin{figure}[!t]
\centering
\includegraphics[width=0.7\linewidth]{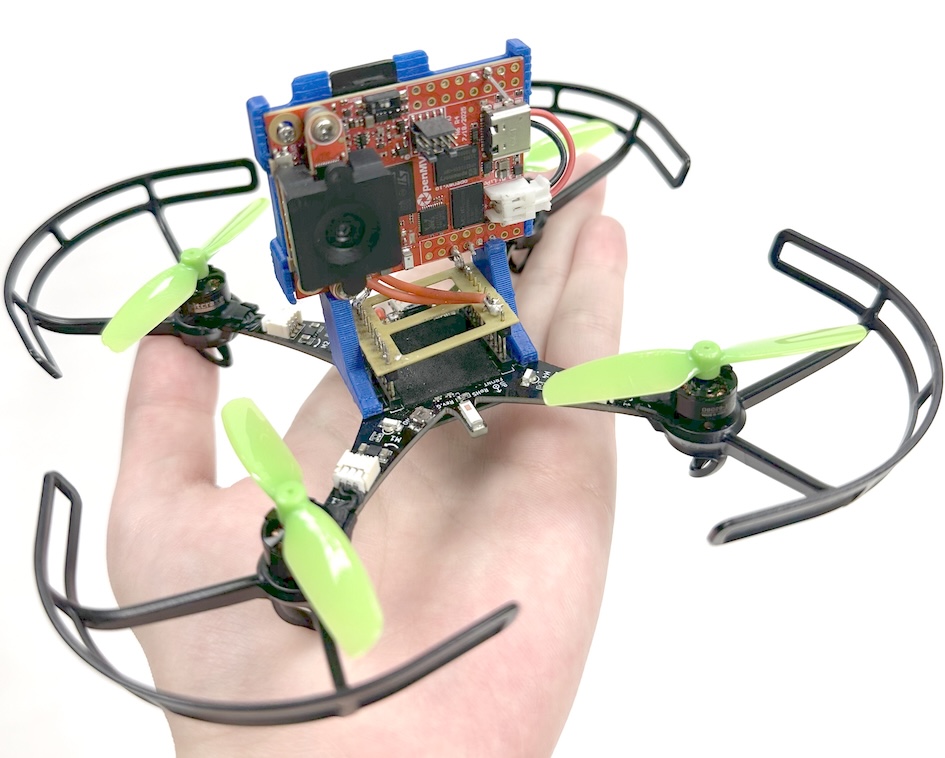}
\caption{Our drone system with event camera and processor}\label{fig:robot}
\vspace{-0.2cm}
\end{figure}
\begin{figure}[h] \centering \includegraphics[width=0.8\linewidth] {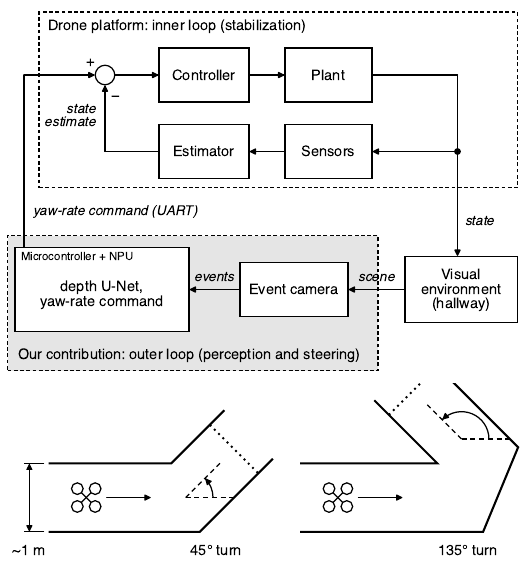} \caption{System architecture: event camera and microcontroller send yaw commands to drone's flight controller. (bottom) Test corridors. Dotted lines indicate success thresholds.} \label{fig:cf_flowchart}
\vspace{-0.2cm}
\end{figure}

Our onboard navigation system combines a monocular event camera (GENX320, Prophesee, Paris, France)  with a microcontroller equipped with a neural processing unit (NPU) (OpenMV Cam N6, San Francisco, based on the STM32N6 microcontroller). We trained an encoder-decoder deep neural network to predict depth by training from a stereo depth camera (Intel RealSense D435). During deployment, the depth camera is not required: the event-based vision system uses onboard compute to construct ternary event masks, execute the depth network on its NPU, and generate yaw-rate commands by comparing predicted depth in the left and right image regions (Figure~\ref{fig:cf_flowchart}). Our network architecture optimizations, quantization, and efficient preprocessing enable perception-to-command pipeline operation at approximately 10~Hz.

We demonstrated our system on a Crazyflie 2.1 Brushless quadrotor equipped with a flowdeck (mass 39~g). Our vision system weighs approximately 18~g, for a total system mass of 56.9~g. Perception and steering execute onboard, operating at a layer above the drone's onboard state estimator and low-level controller, which stabilizes flight. Motivated by the constraints of future insect-scale robots, this palm-sized platform enables us to evaluate embedded event-based navigation and characterize resource requirements that further miniaturization must address. 
As summarized in Table~\ref{tab:platform_comparison}, our integrated
platform is more than 10 times lighter than any previous drone platform equipped with an event camera. Previous work in this area includes neuromorphic
vision and control on a $1000\,\mathrm{g}$ quadrotor~\cite{paredes2024fully},
FPGA-based event and frame processing on the $720\,\mathrm{g}$
SwiftEagle~\cite{vogt2024swifteagle}, and visual attitude estimation
and control on an approximately $750\,\mathrm{g}$
platform~\cite{hagenaars2026all}. More recently, Messikommer et
al.~\cite{messikommer2026approximate} reported learned flight through
clutter on an approximately $780\,\mathrm{g}$ quadrotor. Other works in this area have also addressed event-vision-driven obstacle dodging~\cite{9196877} and insect scale bio-inspired optical flow navigation approaches~\cite{conroy2009}. We note that these prior systems address different and sometimes more challenging tasks and operating conditions.

%To our knowledge, our work represents the first learning-based approach to perform confined-space navigation for aerial robots with an event camera and without any offboard computation. We also discuss the potential for extending this methodology to insect-scale robots and the resource constraints that further miniaturization must address.

Our contributions include: 
 \begin{enumerate}
    \item Introduction of the smallest aerial robot platform to include an event camera.
    \item The first learning-based approach to confined-space navigation on an aerial robot using an event camera. Our system relies entirely on onboard computation, which allows for autonomous operation in radio- and GPS-denied environments. 
    %An integrated event-based depth estimation and reactive steering system for onboard navigation through checkerboard corridors.
    \item A visual navigation pipeline geared to severely limited compute. Our system uses a microcontroller equipped with a 0.6 trillion operations per second (TOPS) neural processing unit and 4~MB of RAM. To obtain the necessary performance, we optimized event preprocessing, tailored our network for the platform's compute hardware, and performed quantization-aware training.
    \item We provide experimental evaluation of collision avoidance in a corridor environment with checkerboard-patterned walls across multiple corridor geometries and initial heading directions. We additionally provide architectural comparisons and measurements of execution time and power consumption.
    \item Open-source release of its software and 3D design file of its board mount at \ifisfinal \eacom{Open Source Link}
\else
(link provided upon acceptance)
\fi    
\end{enumerate}
% \begin{table*}[t]
% \centering
% \caption{Comparison of representative event-camera aerial platforms.
% Mass denotes the reported aircraft mass rather than the sensor or
% processor mass alone. NR indicates that aircraft mass was not reported
% in the reviewed publication. The platforms address different tasks
% and operating conditions.}
% \label{tab:platform_comparison}
% \small
% \renewcommand{\arraystretch}{1.15}
% \begin{tabular*}{\textwidth}{
%     @{\extracolsep{\fill}}
%     l r l l
%     @{}
% }
% \hline
% \textbf{Platform / Reference} &
% \textbf{Mass (g)} &
% \textbf{Onboard Processing} &
% \textbf{Demonstrated Task} \\
% \hline

% Paredes-Vallés et al.~\cite{paredes2024fully}
% & 1000
% & Neuromorphic vision and control
% & Ego-motion control and landing \\

% SwiftEagle~\cite{vogt2024swifteagle}
% & 720
% & FPGA-based processing
% & Event/frame sensing and acquisition \\

% % Bhattacharya et al.~\cite{bhattacharya2024monocular}
% % & NR
% % & Intel Core i7 (Falcon250)
% % & Learned static-obstacle avoidance \\

% Hagenaars et al.~\cite{hagenaars2026all}
% & $\approx 750$
% & NVIDIA Jetson Orin NX
% & Visual attitude estimation and control \\

% Messikommer et al.~\cite{messikommer2026approximate}
% & $\approx 780$
% & NVIDIA Jetson TX2
% & Learned flight through clutter \\

% \hline
% \textbf{Ours}
% & \textbf{56.9}
% & \textbf{OpenMV N6 / Neural-ART NPU}
% & \textbf{Depth-based corridor navigation} \\
% \hline
% \end{tabular*}
% \end{table*}
\begin{table*}[t]
\centering
\caption{Comparison of representative event-camera aerial platforms
with reported aircraft masses. Mass denotes the aircraft mass rather
than the sensor or processor mass alone.}
\label{tab:platform_comparison}
\small
\renewcommand{\arraystretch}{1}
\setlength{\tabcolsep}{4pt}
\begin{tabularx}{\textwidth}{
    @{}
    l
    r
    >{\raggedright\arraybackslash}X
    >{\raggedright\arraybackslash}X
    >{\raggedright\arraybackslash}X
    @{}
}
\hline
\textbf{Platform / Reference} &
\textbf{Mass (g)} &
\textbf{Event Camera} &
\textbf{Onboard Processing} &
\textbf{Demonstrated Task} \\
\hline

Paredes-Vallés et al.~\cite{paredes2024fully}
& 1000
& iniVation DAVIS240C
& Neuromorphic vision and control
& Ego-motion control and landing \\

SwiftEagle~\cite{vogt2024swifteagle}
& 720
& Prophesee GENX320
& FPGA-based processing
& Event/frame sensing and acquisition \\

Hagenaars et al.~\cite{hagenaars2026all}
& $\approx 750$
& iniVation DVXplorer Micro
& NVIDIA Jetson Orin NX
& Visual attitude estimation and control \\

Messikommer et al.~\cite{messikommer2026approximate}
& $\approx 780$
& iniVation DVXplorer Micro
& NVIDIA Jetson TX2
& Learned flight through clutter \\

\hline
\textbf{Ours}
& \textbf{56.9}
& \textbf{Prophesee GENX320}
& \textbf{OpenMV N6 (NPU)}
& \textbf{Visual corridor navigation} \\
\hline
\end{tabularx}
\vspace{-0.6cm}
\end{table*}

% Subsequent sections elaborate on the \zycom{fill in the name of each section}

% \zycom{Add a related work section}

%% file: 2_methodology.tex
\section{METHODOLOGY}
%\subsection{System Overview}
%Our system combines event-based visual sensing, learned depth estimation, and reactive steering for onboard corridor navigation. A GENX320 event camera asynchronously records per-pixel brightness changes. The OpenMV Cam N6 groups these events into batches and constructs ternary event masks, which are processed by a depth estimation network running on its Neural-ART NPU.

%A depth-based steering controller compares predicted depth in the left and right image regions to select a yaw-rate command. The command is smoothed using a first-order filter and transmitted to the Crazyflie over UART. The Crazyflie's onboard state estimator and low-level controllers maintain flight and track the commanded motion, while the horizontal velocity and altitude setpoints remain fixed during navigation.

%All perception and steering computations execute onboard. The following subsections describe the event representation, depth estimation network, embedded deployment procedure, and yaw-rate command generation and control.

\subsection{Depth estimation from events}

\subsubsection{Task overview}

The event-to-depth module estimates a depth map from events captured by the camera. Events, which capture brightness changes on a per-pixel basis, are grouped into event frames and used as input to a depth estimation network. The predicted depth map represents the spatial structure of the scene from the viewpoint of the camera, including the distances to corridor walls, turns, and other visible structures.
The depth network is trained by pairing event frames against ``ground truth'' depth measurements from a stereo camera pair (Intel RealSense D435) while moving through the corridor by hand. We fixed the two cameras at a known relative locations so that depth measurements could be spatially reprojected into the event camera's frame. %The D435 is used only to generate training and evaluation labels.
After training, the flight system relies only on depth estimates from the event camera's depth network. %During deployment, the system estimates depth using only the event camera.

\subsubsection{Data Representation}\label{sec:data-repr}

Our pipeline first takes in a continuous event stream, $\mathcal{E}=\left\{e_k\right\}_{k=1}^\infty$, where each individual event $e_k=\left(t_k,x_k,y_k,p_k\right)$ consists of a timestamp $t_k$, spatial coordinates $(x_k,y_k)$, and a binary polarity $p_k\in\{-1,+1\}$ indicating a decrease or increase in brightness, respectively.

In the context of edge NPU inference, there is limited support for operating on sparse stream data. Thus, we designed an aggregation algorithm to convert the events $\mathcal{E}$ into an event frame. However, due to data collection limitations and inference performance considerations, during inference, we use a standard ternary event mask event frame $\mathbf{x}$, whereas during training we use an enriched event frame $\mathbf{x}'$.

For training, the enriched event frame $\mathbf{x'}$ partitions the continuous event stream $\mathcal{E}$ into discrete temporal windows of 33~ms, further discussed in Section~\ref{sec:Data Collection}. For every pixel coordinate $(x,y)$ within a given time window, we aggregate events using
\[
\mathbf{x'}_{x,y}=\alpha\sum_{k\in\mathcal{K}}p_k,
\]
where $\mathcal{K}=\left\{k\mid(x_k,y_k)=(x,y)\right\}$, and $\alpha=\frac{1}{5}$ was a chosen hand-tuned scaling factor.

During inference, our aggregation algorithm is constrained by performance limitations of the hardware. We opted to use discrete binning of approximate event count rather than windows of time. This converts the slow time tracking calculations into significantly faster integer math and reuses logic employed in the event camera driver, adding no additional latency. We also use a ternary event mask (TEM) $\mathbf{x}$ to encode event frames. This produces a coarser event frame compared to the enriched frame, but improves quantized performance (Section~\ref{sec:quantization}). To construct the TEM, $\mathbf{x}$, we partition the continuous event stream $\mathcal{E}$ into discrete temporal bins of approximately fixed number of events. For each pixel coordinate $(x,y)$ within  a given bin, we accumulate the events by retaining only the polarity $p_k$ of the most recent event that occurred at that location. If no events are recorded at a pixel during the binning interval, its value is set to zero. This process maps the sparse event stream onto a dense spatial tensor $\mathbf{x}\in\{-1,0,1\}^{320\times320}$. We further outline our pre-processing procedure and implementation details in Section~\ref{sec:Event Preprocessing}.

Using either event frame encoding, our model then predicts a metric depth map $\hat{\mathbf{y}}=D(\mathbf{x})$

We found that our asymmetric training-inference input encoding's success is attributable to the relational nature of convolution filters. Because convolutions learn spatial patterns by computing localized filters, training on the richer representation in $\mathbf{x}'$ provides continuous structural cues and smoother spatial gradients. This richer signal allows the model to map structural dependencies and learn robust relations that generalize back onto the original input space. 

\subsubsection{Data Collection}\label{sec:Data Collection}
Event and depth data was collected using the 320~$\times$~320 pixel event camera (GENX320, Prophesee, Paris, France) mounted to a handheld rigid frame that also carried the stereo depth camera (Intel RealSense D435), used as supervision data. To reduce interruptions caused by the limited bandwidth of the USB connection, events were recorded onto the RAM of the microcontroller board as short binary streams. Simultaneously, depth frames and their corresponding timestamps were recorded on a laptop computer. We aligned timestamps to within a roughly 33~ms window by manually comparing event frames with depth images to find the strongest correspondence. Data were collected in an indoor environment in which the walls were patterned by high-contrast checkerboard patterns printed on paper by an ink-jet poster printer. Each segment was captured by holding the camera frame at approximately waist height while walking forward at various lateral positions in the corridor, including near both walls. Training, validation, and test sets consisted of 570, 390, and 217 trajectory segments, respectively.

Because the two cameras observe the environment from different viewpoints, their measurements cannot be paired directly. We first reconstructed images from the event stream using E2Calib~\cite{Muglikar2021CVPR}, which employs a pretrained event-to-image reconstruction network. These reconstructed images enabled the detection of the calibration pattern by Kalibr~\cite{maye2013calibration}. Kalibr then estimated the camera intrinsics and the relative transformation between the event and depth cameras. Using these calibration parameters, each depth map was reprojected onto the 320~$\times$~320 event image plane. Pixels without valid depth measurements were assigned a value of zero.

To match the approximately 30~frames per second (FPS) rate of the depth camera, the event stream was divided into 33~ms windows. Events within each window were accumulated into an event frame and paired with the temporally closest depth frame based on their timestamps. Reprojected depth values were clipped to a maximum depth of 30~m and then normalized by dividing by 30~m. The processed data was stored in HDF5 files as continuous trajectories. Each trajectory contains temporally ordered event frames and their corresponding aligned depth labels, preserving both temporal continuity and event–depth correspondence for model training.

\subsubsection{Architecture}\label{sec:Architecture}

\begin{figure}[htb]
    \centering
    \includegraphics[width=0.9\linewidth]{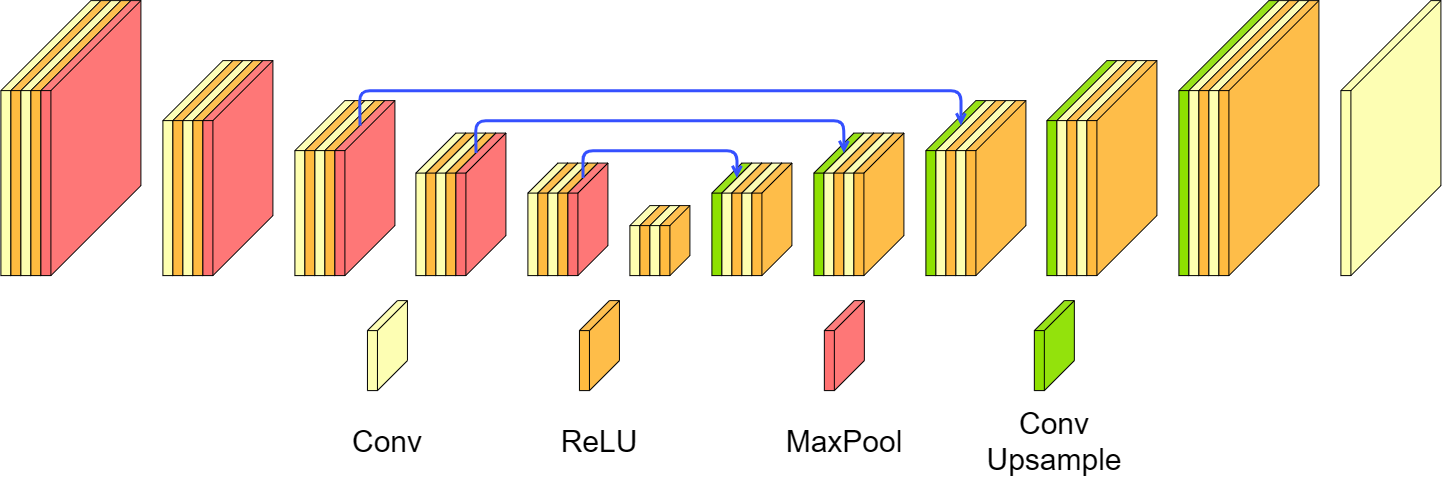}
    \caption{Model architecture.}
    \label{fig:architecture}
\vspace{-0.4cm}
\end{figure}

Our model is based on a U-Net architecture characterized by an encoder-decoder network with skip connections\cite{ronneberger2015u}, with several modifications aimed to improve its performance. U-Net has previously demonstrated its effectiveness for event-based obstacle avoidance \cite{bhattacharya2024monocular}, making it a suitable starting point for our study.
Figure~\ref{fig:architecture} shows our overall depth prediction architecture, taking in a $320\times320$ ternary event mask and outputting a $320\times320$ depth-map.

Our model has 3,336,149 parameters, split across five encoder layers, a two layer bottleneck, five decoder layers, and finally a single convolution head layer.

Each encoder comprises of a double $3\times3$ convolution with ReLU followed by a $2\times2$ pooling layer. The inner three encoders also have skip connections forwarding the high resolution latent just prior to the pooling down-sampler. The bottleneck is another double $3\times3$ convolution with ReLU. We discuss variations and performance tradeoffs to the number of encoder and bottleneck layers in Section~\ref{sec:Ablation}.

Each decoder layer begins with a convolution up-sample layer, a cheaper alternative to a traditional transposed convolution layer. The latent is then immediately concatenated with the prior skip connection with no activations, cropping, or interpolation. This spatially rich latent then passes through another double $3\times3$ convolution with ReLU. At the end of the model, there is a final $1\times1$ convolution head to extract the single-channel depth map from the final latent.

Our architecture also employs a specialized asymmetric encoder-decoder architecture with truncated skip connections. We discuss the specifics of our architecture design and optimization choices in Section~\ref{sec:Architecture Optimizations}. The deployed model uses a convolutional bottleneck. Alternative bottleneck designs, including an LSTM-based variant, are evaluated in Section~\ref{sec:Ablation} as an ablation study.

\subsubsection{Training Procedure}

Our dataset consists of over 1000 real-world trajectories, split into training, validation, and test datasets. Since our objective was to estimate depth in checkerboard environments, the input domain is relatively constrained. As a result, model training converged quickly. We found that a learning rate of $10^{-4}$ using an Adam optimizer without a learning rate scheduler provided timely convergence.

Our loss formulation is computed using square depth error normalized by the ground truth depth, with invalid pixels excluded from the computation. Specifically, for each valid pixel $(i,j)$

\[
\mathcal{L}_{i,j}=\frac{\left(\mathbf{y}_{i,j}-\mathbf{\hat{y}}_{i,j}\right)^2}{\mathbf{y}_{i,j}+\epsilon}.
\]
The final loss is the mean over the set of all valid pixels $\Omega=\{(i,j)\mid\mathbf{y}_{(i,j)}>0\}$

%\[
%\mathcal{L}=\frac{1}{\left|\Omega\right|}\sum_{\left(i,j\right)\in\Omega}\mathcal{L}_{i,j}
%\]

This formulation places greater relative emphasis on errors at smaller depths, while excluding invalid regions of the ground-truth depth map.

\subsubsection{Depth Estimation Results}

We first pretrained the model for five epochs using the standard training procedure. We then performed an additional five epochs of fine-tuning with quantization aware training (QAT) to prepare the model for quantized inference. We further discuss QAT in Section~\ref{sec:quantization}

Although the loss excludes invalid pixels, which constitute a substantial portion of the ground-truth depth maps, the model generalizes beyond the supervised regions and produces valid depth estimates across image regions corresponding to the checkerboard.
%We also observed a highly volatile loss landscape during training. In particular, larger learning rates and batch sizes resulted in overshooting and unstable optimization. We therefore limited the batch size to one.

\begin{figure}[htb]
    \centering
    \includegraphics[width=1\linewidth]{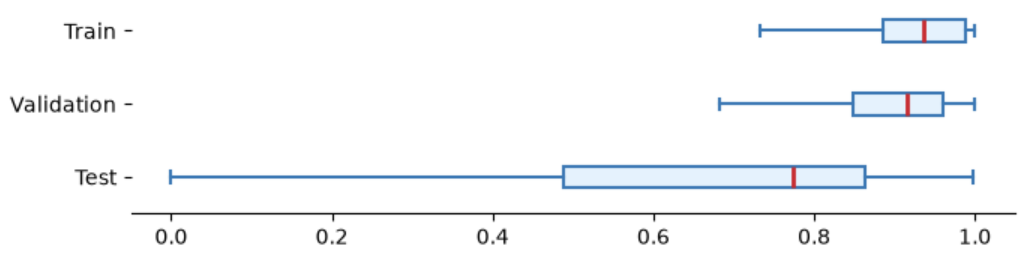}
    \caption{$\delta_1<1.25$ Accuracy Distributions. Outliers are omitted for clarity.}
    \label{fig:accuracy}
    \vspace{-0.4cm}
\end{figure}

\begin{figure}[htb]
    \centering
    \makebox[0.3\linewidth][r]{\textbf{Event Frame}}\hfill
    \makebox[0.3\linewidth][c]{\textbf{Ground Truth}}\hfill
    \makebox[0.3\linewidth][l]{\textbf{Prediction}}
    
    \vspace{0.5em}
    \includegraphics[trim={0 0 0 0.6cm},clip,width=0.9\linewidth]{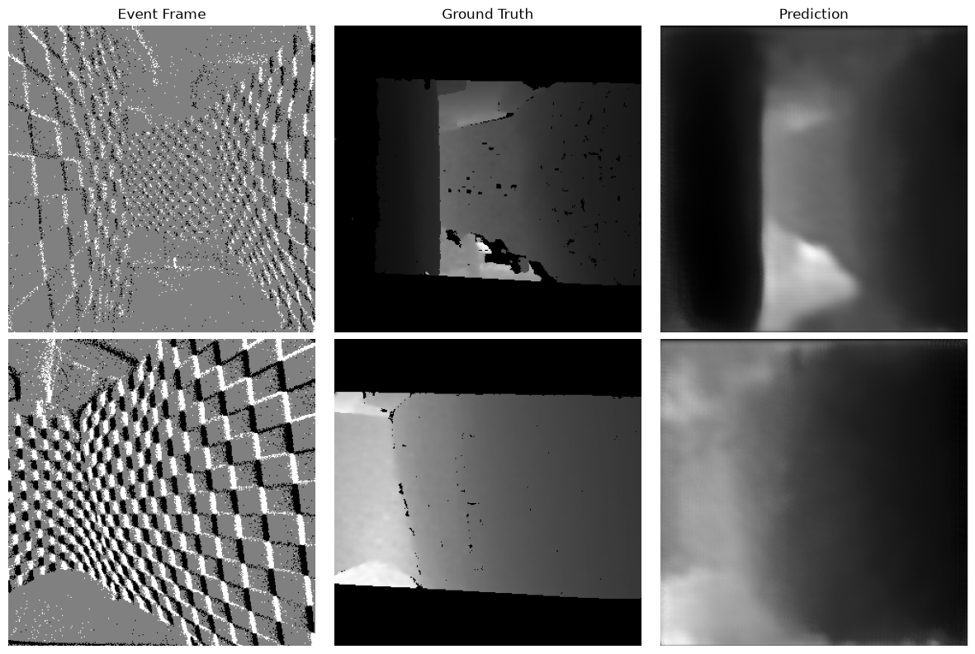}
    \caption{Samples from test dataset. A lighter color in depth frames indicates greater distance.}
    \label{fig:Test Results}
\end{figure}

\begin{figure}[htb]
    \centering
    \makebox[0.3\linewidth][r]{\textbf{Event Frame}}\hfill
    \makebox[0.3\linewidth][c]{\textbf{No Enrichment}}\hfill
    \makebox[0.3\linewidth][l]{\textbf{Quantized}}
    
    \vspace{0.5em}
    \includegraphics[trim={0 0 0 0.7cm},clip,width=0.9\linewidth]{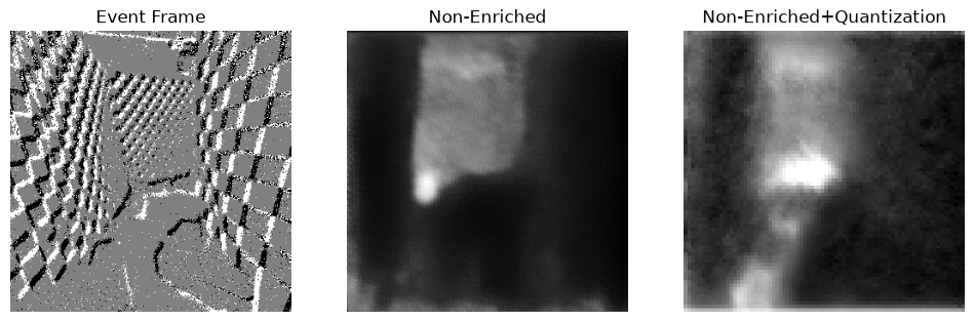}
    \caption{Sample from Deployment.}
    \label{fig:Deploy Results}
    \vspace{-0.4cm}
\end{figure}

The model performs exceptionally well on both the training and validation datasets collected alongside the depth camera. Qualitatively, the performance on the test dataset was also sufficient. We used the $\delta_1<1.25$ metric to measure accuracy, and found means of $92\%$, $89\%$, and $66\%$ on the training, validation, and test datasets, respectively. The mean on the test dataset was dragged down by a wide distribution (Figure~\ref{fig:accuracy}). Figure~\ref{fig:Test Results} shows the enriched event frame $\mathbf{x}'$. the ground truth $\mathbf{y}$ and the depth prediction $\hat{\mathbf{y}}$ from test dataset.
In the test samples, it is apparent that the model is correctly replicating the important features present in the ground truth. Notably, there is a clear edge where the walls clip out of view, and there is a continuous gradient along the turning hallway. Furthermore, the model predicts a reasonable depth even at locations where the ground truth provides no supervision, as shown by the black pixels in ground truth $\mathbf{y}$ image (Figure~\ref{fig:Test Results}). However, inference results without enrichment and after quantization are slightly worse (Figure~\ref{fig:Deploy Results}).

It is apparent that without enrichment, the prediction is much coarser. Furthermore, invalid areas (such as the ground) are now abruptly black rather than a gradual gradient. The quantized model running on the NPU carries the same faults, with the inclusion of noticeable checkerboard artifacts.

Nonetheless, the model still captures the relative depth with sufficient accuracy, as we later discuss in Section~\ref{sec:Collision Avoidance}. Furthermore, we empirically found that training on a non-enriched dataset led to even poorer results and longer training times, implying the granularity loss during deployment is inevitable.

\subsection{Edge AI}
Deploying the full deep learning model directly on the edge device---the NPU of the onboard microcontroller (OpenMV N6)---is infeasible due to its limited memory capacity and computation constraints. In addition, edge NPUs are primarily designed to operate on fixed-shape tensors, with limited support for processing asynchronous, continuously arriving event streams. We therefore developed a low-latency pre-processing pipeline to convert the incoming event stream into fixed-size event frames suitable for onboard inference.

\subsubsection{Event Stream Pre-Processing}\label{sec:Event Preprocessing}

Microcontroller platforms typically provide substantially limited software environments compared to conventional desktop or embedded Linux systems. In particular, many high-level Python and NumPy operations are unavailable or prohibitively slow in MicroPython \cite{voros_ulab}. To reduce pre-processing latency, we implemented the event-to-frame pipeline using MicroPython Viper, which allows performance-critical code to execute as native machine code rather than through the interpreter.

We construct event frames using an approximate fixed event-count interval set to $2^{16}$ events and begin processing once approximately $10\%$ of the buffer has been filled, corresponding to roughly $6.6\times10^3$ events per frame. This algorithm leverages the built-in C driver for the event camera and results in very low latencies. We discard both timestamps and event-density information during this process, allowing the pipeline to operate entirely using integer arithmetic. Because the event rate in our experiment remains relatively consistent, our batches corresponds to approximately 100~ms of observations under typical operating conditions.

\subsubsection{Architecture Optimizations}\label{sec:Architecture Optimizations}

Edge NPUs such as the Neural-ART NPU provide limited support for neural network operations. Furthermore, some supported operations cannot be efficiently executed on the NPU, and instead fall back to software implementations \cite{stmicroelectronics_neuralart_2025}. The NPU also provides only 1792~KiB of on chip memory for intermediate activations. Consequentially, our model architecture had to be substantially modified to reduce activation memory and avoid computationally expensive operations while preserving depth-prediction accuracy.

Our U-Net architecture was therefore modified to satisfy these hardware constraints. Since the decoder operates at progressively higher spatial resolutions, it requires substantially more activation memory than the encoder. We consequentially use an asymmetric encoder-decoder structure and reduce the number of channels in the final decoder layers.

We also found that concatenation-based skip connection substantially increase activation memory because the latents from the encoder and decoder must be stored simultaneously. To reduce this memory requirement, we removed the concatenation-based skip connections from the two highest resolution decoder stages.

Finally, the hardware implementation of transposed convolution layers on the Nerual-ART NPU is less efficient than that of standard convolution layers. We therefore replaced transposed convolutions with standard convolutions followed by pixel shuffle upsampling. Specifically, the convolution increases the number of output channels by a factor of four, after which the pixel shuffle rearranges these channels to produce a two fold increase in spatial resolution. This achieves the required upsampling while relying on operations that are more efficiently supported by the NPU.

\subsubsection{Quantization}\label{sec:quantization}

To address the limit memory capacity and 8-bit integer representation expected by our NPU, we employ both quantization aware training (QAT) and post training quantization (PTQ).

Our QAT pipeline first pretrains the model using standard floating-point training. The resulting model is then fine-tuned with int8 per-tensor activations and int8 per-channels weights. The QAT model is exported in fp32 format and subsequently passes through the PTQ and optimization pipeline.

We use a calibration dataset representative of the deployment environment to perform PTQ using the ONNX Quantize–Dequantize (QDQ) representation. During this process, activation and parameter ranges are used to determine the corresponding quantization scale factors and zero points. The resulting QDQ model is then compiled using the ST Edge AI compiler, which converts the quantized representation into a model suitable for native execution on the Nerual-ART NPU.

The efficacy of the calibration dataset is related to the size of the input space. Specifically, larger input spaces have worse PTQ since the parameter fitting must solve for a larger range of input. To this extent, we reduced the inference input space by using TEMs rather than event accumulation. We empirically found this optimization has negligible consequences on accuracy, and in fact improves navigation due to better quantization.

\subsection{Yaw Rate Command Generation}
\label{sec:yaw-rate-prediction}

After obtaining a depth map from the neural network, we use a non-learning-based controller to determine the commanded angular velocity. This algorithm runs on the microcontroller board after the depth predictor finishes, while concurrently sampling events to minimize latency. First, the predicted depth map is clipped to nonnegative values according to $\mathbf{D}=\operatorname{ReLU}\left(\hat{\mathbf{y}}\right)$. 
%\[ \mathbf{D}=\operatorname{ReLU}\left(\hat{\mathbf{y}}\right) \]
We then divide the $320\times320$ depth map into left and right regions, each consisting of the outermost $100$ pixel columns. The aggregate metric depth in each region is computed as

\[
D_L=\sum_{i=1}^{320}\sum_{j=1}^{100}\mathbf{D}_{i,j}
\qquad
D_R=\sum_{i=1}^{320}\sum_{j=221}^{320}\mathbf{D}_{i,j}.
\]
The commanded yaw rate is then selected according to the region with the greater aggregate metric depth using a bang-bang controller

\[
w_{cmd}=
\begin{cases} 
+30 & \text{if } D_L \geq D_R \\
-30 & \text{otherwise.}
\end{cases}
\]
A positive yaw rate corresponds to turning towards the left region. Thus, the controller preferentially turns towards the region containing the greatest aggregate distance. Because this algorithm relies on only the relative depth between the left and right regions, we reduce latency by skipping full dequantization of the output depth tensor. Instead, we only apply the integer zero point to re-center depths.

Finally, we apply a first-order linear filter to smooth the commanded angular velocity

\[
w_t=\beta w_{t-1}+(1-\beta)w_{cmd}.
\]
The experimentally-chosen smoothing factor was $\beta=0.6$. Filtering reduces the effect of frame-to-frame variations in the predicted depth map and produces a smoother flight path.

\subsection{Yaw Rate Control}
\begin{figure}[tb]
    \centering
    \includegraphics[width=0.9\linewidth]{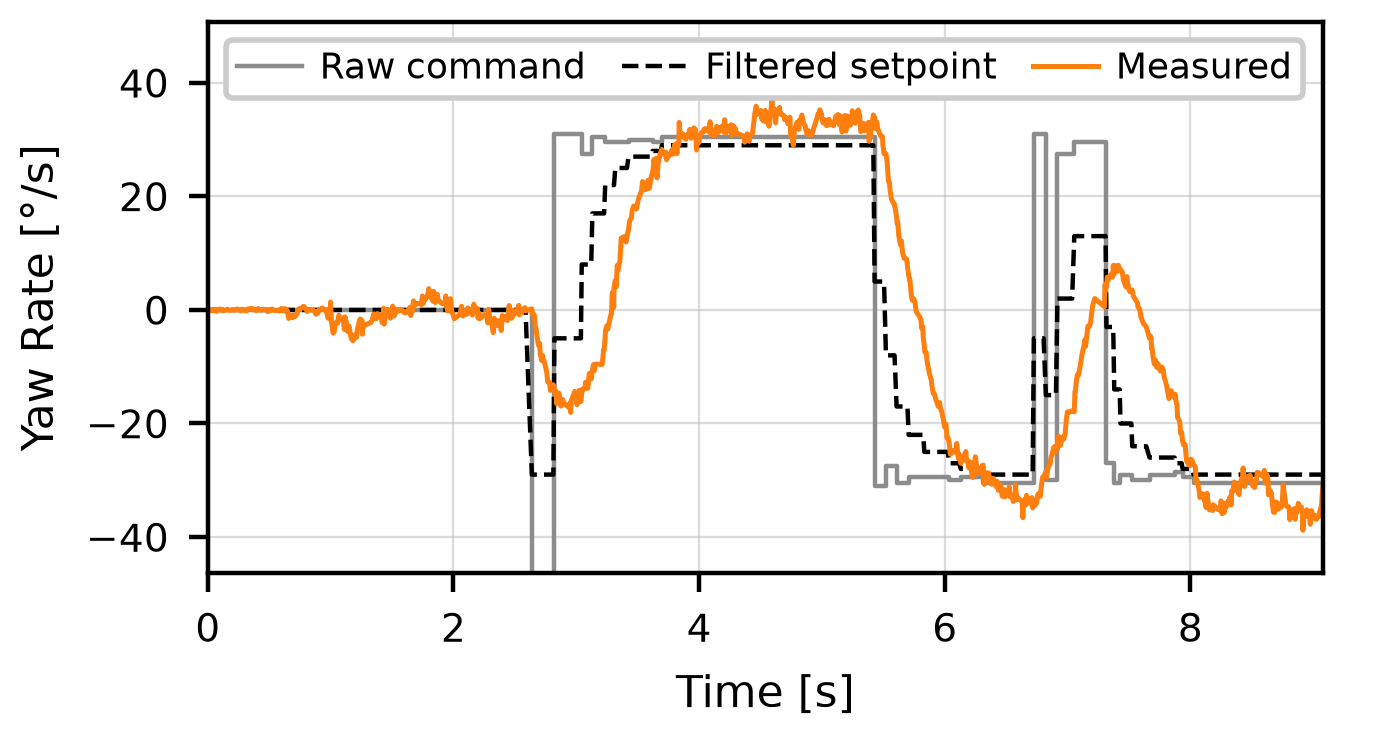}
    \caption{Yaw rate through the controller: raw command $w_{cmd}$, filtered
setpoint $w_t$, yaw rate as measured by the drone's onboard gyroscope.}
    \label{fig:yawchain}
\vspace{-0.5cm}
\end{figure}

The yaw rate command $w_t$ from Section~\ref{sec:yaw-rate-prediction} is sent to the drone's flight control firmware, which we use unmodified. This command constitutes an input to change the drone's heading setpoint, which is regulated by a PID controller~\cite{bitcraze_controller_pid}. We measured the rise time (10--90\%) for a 45\,deg/s step command, giving 419, 432, and 439\,ms on three different flights, with first-peak overshoots of 9.1, 10.4, and 16.8\,\%, respectively. The perception pipeline emits a new yaw rate every 100\,ms, well inside the 419--439\,ms closed-loop rise time, resulting in a smoothed yaw rate that tracks a running mean, allowing the command to be somewhat coarse (Figure~\ref{fig:yawchain}). %The filter of Section~II-C smooths it further, with a time constant of about 196\,ms ($\tau = -T/\ln(\beta)$, with $T = 100$\,ms and $\beta=0.6$), which puts the setpoint's own rise close to the loop's.  shows this in flight.

%% file: 3_simulation.tex
% \section{Simulation Environment}
% this section is for the RL paper.
% We choose Isaac Lab as the simulation environment.

% We build the corridor and the obstacles along the way for the crazyflie to navigate through. 

%% file: 4_model_training.tex
% \section{model training}
% this section is for the RL paper.
% \subsection{imitation learning}

% \subsection{PPO training}

%% file: 5_hardware_platform.tex
\section{Hardware platform}

%We built a robot platform using a brushless Crazyflie, an OpenMV Cam N6 board, and a GenX320 event-camera module.

% \begin{figure}[!b]
% \centering
% \centering\includegraphics[width=8cm]{figures/Crazyfliephoto.png}
% \caption{Integrated robot platform next to a ruler and marker.}\label{fig:robot}
% \vspace{-0.6cm}
% \end{figure}

\subsection{Drone Platform}
We used a 39~g palm-sized four-rotor drone with an open-source controller firmware (Brushless Crazyflie 2.1 and Flowdeck, Bitcraze, Inc., Sweden). Brushless motors provide improved efficiency and lift compared to brushed motors. We introduce a 3D printed mounting enclosure to hold the event camera and microcontroller board (Figure~\ref{fig:robot}), for a total additional payload of approximately 18~g. The architecture of  the system is illustrated in Figure~\ref{fig:cf_flowchart}.

\subsection{Integrating the Event Camera and Microcontroller Board}

%The microcontroller board used in this work is the OpenMV Cam N6, a low-power and lightweight platform capable of real-time machine vision. It is integrated with the GenX320 event camera module to enable event-based visual sensing. The GenX320 event-based sensor was selected, as it is light-weight, low power consumption and well-suited for capturing rapid changes in the visual field. The N6 also has an onboard Neural-ART NPU for inference acceleration.

The event camera (GENX320) and microcontroller board (OpenMV Cam N6) were mounted on top of the drone within a protective enclosure (Section~\ref{sec:3d-printed-enclosure}). Communication between the drone and the camera use a packet structure transmitted over a serial Universal Asynchronous Receiver/Transmitter (UART) connection at 115200 bits per second (BPS).

Power is provided from the drone's lithium polymer (Lipo) battery connected to the drone’s VCOM and GND pins, providing up to 4.0 V via the board’s integrated Li-Po support circuitry. We soldered an additional $220$~$\mu$F capacitor to guard against voltage sags during takeoff and abrupt maneuvers.

The event camera board uses its vision pipeline to produce a commanded body-frame yaw rate $w_t$ for the drone to ensure it avoids walls. We obtained an update rate of approximately 10~Hz, which allows a rapid response to static obstacles. Importantly, this loop is decoupled from the drone’s attitude control loop, which must operate at a significantly faster 500~Hz to maintain stable flight. This separation enables the depth predictor model to run independently, without compromising the drone’s flight stability.

\subsection{3D Printed Protective Enclosure}
\label{sec:3d-printed-enclosure}
We secured the OpenMV board to the drone using a 3.35\,g 3D-printed protective enclosure (Figure~\ref{fig:robot}). It has three design objectives: (1) secure attachment of the board to the Crazyflie, (2) protection of the board from impact, and (3) vertical displacement between the Crazyflie and the GenX320 sensor. Objective (3) ensures that the drone's frame and propellers are not in the event stream. We mounted the board horizontally to keep the center of mass low. We printed the enclosure from PLA with 10\% infill.

%% file: 6_experiments.tex
\section{Experiments}

We evaluated our system along three dimensions:
\begin{itemize}
    \item Collision avoidance performance
    \item Inference and pipeline performance
    \item Power consumption
\end{itemize}
%Together, these experiments characterize both the end-to-end navigation behavior and the resource requirements of the deployed system on the OpenMV N6.
\subsection{Collision Avoidance}\label{sec:Collision Avoidance}
We evaluated the depth estimation and navigation pipeline using two system controller configurations, in checkerboard hallways that were not included in the depth network's training dataset. Both configurations were tested on $45^\circ$, $90^\circ$, and $135^\circ$ turns in both directions (Figure~\ref{fig:cf_flowchart}), with initial heading offsets of up to $60^\circ$ relative to the hallway's initial axis. For each controller configuration, we conducted 10~trials per turn angle and direction.

Configuration 1 used a variant of the network described in Section~\ref{sec:Architecture}, with an additional ReLU activation after each upsampling operation. Because valid reference depth measurements were concentrated near the image center, the depth-based steering controller was restricted to the central 120 rows of the predicted depth map. Within this vertical region, the controller compared aggregate depth values in the outermost 100 columns on the left and right.

Configuration 2 omitted the post-upsampling ReLU activations and expanded the steering computation to all 320 rows, while retaining the same left and right column regions. These changes were motivated by the hypothesis that using predictions over a larger image region could improve steering through sharper turns.

\begin{figure}
    \centering
    \includegraphics[width=0.6\linewidth]{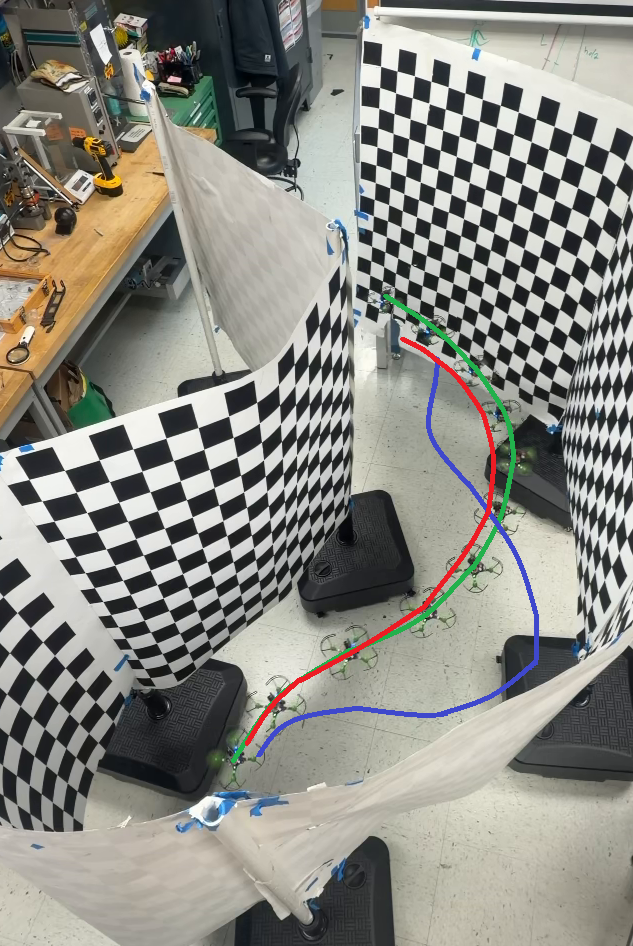}
    \caption{Image of three superimposed trajectories of the drone flying through the corridor test environment with a $90^\circ$~degrees right turn. Each flight begins at the open (far) end of the fabricated corridor. The drone successfully turns right to avoid colliding with the wall.}
    \label{fig:flying}
\end{figure}

Table~\ref{tab:Experiment Results} summarizes the navigation results, where we consider success in reaching the end of the fabricated hallway without touching the side walls. Configuration 1 achieved 100\% success for $45^\circ$ turns, 80\% and 40\% success for left and right $90^\circ$ turns, respectively, and no successful trials for $135^\circ$ turns. Configuration 2 achieved 100\% success in the reported trials across all tested turn angles and directions. These results demonstrate improved navigation performance for the second configuration under the tested conditions. Because the network activations and steering region were changed together, the comparison evaluates their combined effect and does not isolate the contribution of either modification. Figure~\ref{fig:flying} also depicts three different right-turning flights.

\begin{table}[ht]
\centering
\caption{Experiment Success Results}
\label{tab:Experiment Results}
\begin{NiceTabular}{|c|c|c|c|}[hvlines] % 
    \CodeBefore
    \Body
        Turn Angle & Dir. & Conf. 1 Succ. (\%) & Conf. 2 Succ. (\%) \\
        \noalign{\hrule height 0.8pt}
        $45^\circ$ & Left & 100 & 100 \\
        $45^\circ$ & Right & 100 & 100 \\
        $90^\circ$ & Left & 80 & 100 \\
        $90^\circ$ & Right & 40 & 100 \\
        $135^\circ$ & Left & 0 & 100 \\
        $135^\circ$ & Right & 0 & 100 \\
\end{NiceTabular}
\vspace{-0.4cm}
\end{table}
\subsection{Performance}
We measured the execution time of the perception pipeline on the OpenMV N6 to determine whether the proposed system can operate at a sufficiently high update rate for closed loop flight. The measurements include event pre-processing, inference, and CV post-processing, allowing us the characterize the performance of the complete deployed perception pipeline.

Without the optimized Viper implementation, the pre-processing pipeline alone operated at less than $1$~Hz, making real-time closed loop operation infeasible. Re-implementing the performance-critical event-processing operations using MicroPyton Viper and CPU friendly operations increased the pipeline rate to above $20$~Hz. This allows asynchronously sampling events at $100$~ms intervals without blocking, as described in Section~\ref{sec:Event Preprocessing}.

We also evaluated replacing the transposed convolution layers with standard convolutions followed by pixel shuffle, as described in Section~\ref{sec:Architecture Optimizations}. This modification did not produce a measurable improvement in inference speed, but it did reduce the memory usage. This allowed us to deploy a model with more encoder layers without a significant speed penalty.

\subsection{Power Usage}

We measured the power consumption of the OpenMV N6 using a Nordic Power Profiler Kit II in ammeter mode. The average supply voltage was measured independently using an MSO1104 signal analyzer. The objective of this experiment was to characterize the incremental power required by neural network inference and determine whether the computational workload is compatible with the power constraints of future insect-scale robotic platforms.

To isolate the N6, we placed the ammeter between the Crazyflie VCOM rail and the N6 board while retaining the LiPo battery as the power source. We first measured the N6 while running without event frame generation, machine-learning inference, or the CV head, and then repeated the measurement with the complete perception pipeline enabled.

Without the bulk of the pipeline, the N6 consumed an average of $548$~mW. With the complete machine-learning pipeline enabled, average power consumption increased to $587$~mW, corresponding to an additional $39$~mW relative to the baseline. The inference-enabled configuration also exhibited transient peaks of up to $1340$~mW. These peaks occurred at $100$~ms intervals and aligned with the start of each inference call.

The relatively small increase in average power consumption indicated that the neural-network inference workload contributes a limited amount to the total average N6 power consumption. However, the instantaneous power peaks are substantially larger than the baseline and should be considered when designing the power delivery system for a smaller platform. In particular, a future insect-scale implementation would need to accommodate both the average energy consumption and the transient current demand associated with inference.

%% file: 7_ablation_study.tex
\section{Ablation study}\label{sec:Ablation}

To evaluate architectural trade-offs, we compared the final deployed architecture, referred to here as the baseline, with variants that modify the encoder-decoder depth or bottleneck structure. These variants include an LSTM-based bottleneck that was evaluated as an alternative but was not used in the deployed model. We evaluated each model in terms of parameter count, inference latency, and $\delta_1$ depth accuracy. The results are summarized in Table~\ref{tab:Ablation}.

\begin{table}[htbp]
\centering
\caption{Ablation Study Results}
\label{tab:Ablation}
\begin{NiceTabular}{|c|c|c|c|}[hvlines] % 
    \CodeBefore
    \rowcolor{gray!20}{2}
    \cellcolor{green!20}{3-2}
    \cellcolor{red!20}{4-2}
    \cellcolor{green!20}{5-2}
    \cellcolor{red!20}{6-2}
    \cellcolor{red!20}{7-2}
    \cellcolor{green!20}{3-3}
    \cellcolor{red!20}{4-3}
    \cellcolor{green!20}{5-3}
    \cellcolor{red!20}{6-3}
    \cellcolor{red!20}{7-3}
    \cellcolor{red!20}{3-4}
    \cellcolor{green!20}{4-4}
    \cellcolor{red!20}{5-4}
    \cellcolor{green!20}{6-4}
    \cellcolor{green!20}{7-4}
    \Body
        Model & Param. & Lat.(ms) & $\delta_1$(\%) \\
        \noalign{\hrule height 0.8pt} 
        Baseline & 3336k &  51.27 & 89.3 \\
        Rem. Enc/Dec & 828k & 44.26 & 80.4 \\
        Add. Enc/Dec & 15726k & 76.85 & 92.5 \\
        Rem. Bottleneck & 2746k & 49.48 & 61.0 \\
        Add. Bottleneck & 3926k & 52.45 & 90.0 \\
        LSTM Bottleneck & 10708k & 120.93 & 95.5 \\
\end{NiceTabular}
\end{table}

The ablation study demonstrates the trade-off between model accuracy and computational cost. Increasing the model capacity generally improves depth prediction accuracy, although the gains are relatively small compared with the corresponding increase in computational cost. The largest improvement is obtained by replacing the baseline bottleneck with an LSTM-based bottleneck, which increases $\delta_1$ accuracy by $6.2$ percentage points. However, the modification more than double inference latency, increasing it by $136\%$.

The encoder-decoder ablations exhibit a similar trade-off. Removing an encoder and decoder pair reduces the parameter count from $3.34$~M to $0.83$~M, and decreases latency from $51.27$~ms to $44.26$~ms. However, it also reduced the $\delta_1$ accuracy from $89.3\%$ to $80.4\%$. Conversely, adding a pair improves the $\delta_1$ accuracy to $92.5\%$, but increases latency to $76.85$~ms. These results suggest that the additional encoder-decoder capacity provides measurable accuracy improvements, bit with a substantial computation cost.

The bottleneck ablations show a similar pattern. Removing a convolution layer substantially reduces the accuracy to $61.0\%$. Adding another layer produces a modest improvement to $90.0\%$. The LSTM bottleneck provides the highest accuracy, but incurs the largest latency.

For the intended application, these accuracy improvements must be considered in the context of the downstream control task. The controller does not require a perfectly accuracy metric depth map. It primarily requires sufficient relative spacial information to distinguish regions of greater and lesser free space. Consequentially, improvements in pixel-wise depth accuracy have diminishing value when they are accompanied by increases in inference latency.

The baseline model therefore provides a favorable operating point for the target platform.

%% file: 8_conclusion.tex
\section{Conclusion}
We present a visual navigation system based on an onboard event camera and onboard compute that is able to navigate a confined corridor fully autonomously on a palm-sized drone. Our system, which weighs less than 60~g, is an order of magnitude lighter than previous drones that employed event cameras. The small scale of this drone facilitates operation in confined spaces and improves safety around humans. 

Our system combines learned depth estimation with reactive steering. To obtain the necessary performance on the limited compute of a microcontroller equipped with a neural processing unit (NPU), we introduced hardware-oriented network design refinements,
quantization-aware training, and efficient event preprocessing to enable perception and steering at approximately $10\,\mathrm{Hz}$ without offboard
computation. The final configuration achieved $100\%$ success in the reported checkerboard corridor trials spanning $45^\circ$,
$90^\circ$, and $135^\circ$ turns in both directions. Onboard compute consumed an average of $587\,\mathrm{mW}$ while executing the
complete perception and steering pipeline. This is approximately an order of magnitude less than the flight power of approximately 5 W. 

The low latency of event cameras is well suited to the dynamics of small drones, which accelerate faster with reducing scale~\cite{kumar2012}. Future work will expand the generality of our visual pipeline to allow operating on non-checkerboard patterns. The reactive obstacle avoidance demonstrated here is a necessary capability for higher-level tasks such as search and source-finding~\cite{Floreano2015}. These findings also represent a starting point for further reductions in power consumption, compute requirements, and sensor mass toward deployment on insect scale systems.

%% file: references.bib
@Article{kumar2012,
  author    = {Kumar, Vijay and Michael, Nathan},
  title     = {Opportunities and challenges with autonomous micro aerial vehicles},
  journal   = {The International Journal of Robotics Research},
  year      = {2012},
  volume    = {31},
  number    = {11},
  pages     = {1279--1291},
  publisher = {SAGE Publications},
}

@Article{Floreano2015,
  Title                    = {Science, technology and the future of small autonomous drones},
  Author                   = {Floreano, Dario and Wood, Robert J},
  Journal                  = {Nature},
  Year                     = {2015},
  Number                   = {7553},
  Pages                    = {460--466},
  Volume                   = {521},
  Publisher                = {Nature Publishing Group}
}

@article{messikommer2026approximate,
  title={Approximate imitation learning for event-based quadrotor flight in cluttered environments},
  author={Messikommer, Nico and Xing, Jiaxu and Bauersfeld, Leonard and Cannici, Marco and Aljalbout, Elie and Scaramuzza, Davide},
  journal={arXiv preprint arXiv:2603.07578},
  year={2026}
}

@article{hagenaars2026all,
  title={All eyes, no IMU: learning flight attitude from vision alone},
  author={Hagenaars, Jesse J and Stroobants, Stein and Boht{\'e}, Sander M and De Croon, Guido CHE},
  journal={npj Robotics},
  volume={4},
  number={1},
  pages={21},
  year={2026},
  publisher={Nature Publishing Group UK, London}
}

@inproceedings{vogt2024swifteagle,
  title={SwiftEagle: An Advanced Open-Source, Miniaturized FPGA UAS Platform with Dual DVS/Frame Camera for Cutting-Edge Low-Latency Autonomous Algorithms},
  author={Vogt, Christian and Jost, Michael and Magno, Michele},
  booktitle={2024 IEEE/RSJ International Conference on Intelligent Robots and Systems (IROS)},
  pages={8134--8140},
  year={2024},
  organization={IEEE}
}

@article{paredes2024fully,
  title={Fully neuromorphic vision and control for autonomous drone flight},
  author={Paredes-Vall{\'e}s, Federico and Hagenaars, Jesse J and Dupeyroux, Julien and Stroobants, Stein and Xu, Yingfu and de Croon, Guido CHE},
  journal={Science Robotics},
  volume={9},
  number={90},
  pages={eadi0591},
  year={2024},
  publisher={American Association for the Advancement of Science}
}

@article{gallego2020event,
  title={Event-based vision: A survey},
  author={Gallego, Guillermo and Delbr{\"u}ck, Tobi and Orchard, Garrick and Bartolozzi, Chiara and Taba, Brian and Censi, Andrea and Leutenegger, Stefan and Davison, Andrew J and Conradt, J{\"o}rg and Daniilidis, Kostas and others},
  journal={IEEE transactions on pattern analysis and machine intelligence},
  volume={44},
  number={1},
  pages={154--180},
  year={2020},
  publisher={IEEE}
}

@article{bhattacharya2024monocular,
  title={Monocular event-based vision for obstacle avoidance with a quadrotor},
  author={Bhattacharya, Anish and Cannici, Marco and Rao, Nishanth and Tao, Yuezhan and Kumar, Vijay and Matni, Nikolai and Scaramuzza, Davide},
  journal={arXiv preprint arXiv:2411.03303},
  year={2024}
}

@article{ronneberger2015u,
  title={U-Net: Convolutional Networks for Biomedical Image Segmentation},
  author={Ronneberger, Olaf and Fischer, Philipp and Brox, Thomas},
  journal={arXiv preprint arXiv:1505.04597},
  year={2015}
}

@misc{bitcraze_controller_pid,
  author = {{Bitcraze}},
  title = {Crazyflie firmware: PID controller implementation},
  year = {2026},
  howpublished = {\url{https://github.com/bitcraze/crazyflie-firmware}},
  note = {Source file src/modules/src/controller/controller\_pid.c, commit 75f4d4f6, accessed 2026-08-18},
}

@misc{voros_ulab,
  author       = {Vörös, Zoltán},
  title        = {micropython-ulab: A numpy-like fast vector module for MicroPython, CircuitPython, and their derivatives},
  url          = {https://github.com/v923z/micropython-ulab},
  year         = {2019}
}

@manual{stmicroelectronics_neuralart_2025,
  title        = {ST Neural-ART NPU - Supported operators and limitations},
  author       = {{STMicroelectronics}},
  year         = {2025},
  edition      = {Revision 1.3},
  note         = {ST Edge AI Core Technology 4.0.0},
  organization = {STMicroelectronics},
  url          = {https://stedgeai-dc.st.com/assets/embedded-docs/stneuralart_operator_support.html}
}

@inproceedings{Muglikar2021CVPR,
    author = {Manasi Muglikar and Mathias Gehrig and Daniel Gehrig and Davide Scaramuzza},
    title = {How to Calibrate Your Event Camera},
    booktitle ={{IEEE} Conf. Comput. Vis. Pattern Recog. Workshops (CVPRW)} ,
    year = {2021}
}

@inproceedings{maye2013calibration,
    author = {J. Maye and P. Furgale and R. Siegwart},
    title = {Self-supervised calibration for robotic systems.},
    booktitle ={2013 IEEE Intelligent Vehicles Symposium (IV)},
    pages = {473–480},
    year = {2013}
}

@inproceedings{9196877,
  author={Sanket, Nitin J. and Parameshwara, Chethan M. and Singh, Chahat Deep and Kuruttukulam, Ashwin V. and Fermüller, Cornelia and Scaramuzza, Davide and Aloimonos, Yiannis},
  booktitle={2020 IEEE International Conference on Robotics and Automation (ICRA)}, 
  title={EVDodgeNet: Deep Dynamic Obstacle Dodging with Event Cameras}, 
  year={2020},
  volume={},
  number={},
  pages={10651-10657},
  doi={10.1109/ICRA40945.2020.9196877}}

@article{conroy2009,
  title = {Implementation of wide-field integration of optic flow for autonomous quadrotor navigation},
  volume = {27},
  ISSN = {1573-7527},
  url = {http://dx.doi.org/10.1007/s10514-009-9140-0},
  DOI = {10.1007/s10514-009-9140-0},
  number = {3},
  journal = {Autonomous Robots},
  publisher = {Springer Science and Business Media LLC},
  author = {Conroy,  Joseph and Gremillion,  Gregory and Ranganathan,  Badri and Humbert,  J. Sean},
  year = {2009},
  month = Aug,
  pages = {189–198}
}
